\pdfoutput=1
\documentclass{article}
\usepackage{spconf,float,amsmath,amssymb,graphicx,booktabs,multirow,xcolor,tikz,url,flushend}
\usetikzlibrary{arrows.meta,positioning,calc}
\usepackage[hidelinks]{hyperref}
\hypersetup{pdftitle={Not All Token Flips Matter: Measuring Functional Fragility of Neural Speech Tokenizers},
  pdfauthor={Mohammad Khalooei, Mohammad Sabokrou},
  pdfkeywords={speech tokenizers, neural audio codecs, robustness, adversarial examples, attribution}}
\graphicspath{{figures/}}
\IfFileExists{numbers.tex}{

\newcommand{\DacInterventionEvalAurc}{0.85}

\newcommand{\DacInterventionEvalCtmNinetyMed}{0.09}

\newcommand{\DacInterventionEvalRecAtFiveMed}{0.70}

\newcommand{\DacRandomEvalCtmNinetyMed}{0.30}

\newcommand{\DacRandomEvalRecAtFiveMed}{0.18}

\newcommand{\DacRvqEarlyEvalAurc}{0.83}

\newcommand{\DacEnergyEvalAurc}{0.79}

\newcommand{\DacGradientEvalAurc}{0.72}

\newcommand{\DacMarginEvalAurc}{0.70}

\newcommand{\DacFrameBlockEvalRecAtFiveMed}{0.65}

\newcommand{\DacInterventionEvalTwoAurc}{0.86}

\newcommand{\DacRandomEvalTwoAurc}{0.69}

\newcommand{\MimiInterventionEvalAurc}{0.80}

\newcommand{\MimiInterventionEvalRecAtFiveMed}{0.64}

\newcommand{\MimiRandomEvalCtmNinetyMed}{0.70}

\newcommand{\MimiRandomEvalRecAtFiveMed}{0.01}

\newcommand{\MimiDisplacementEvalAurc}{0.72}

\newcommand{\MimiEnergyEvalAurc}{0.67}

\newcommand{\MimiGradientEvalAurc}{0.51}

\newcommand{\MimiMarginEvalAurc}{0.38}

\newcommand{\MimiFrameBlockEvalRecAtFiveMed}{0.49}

\newcommand{\MimiInterventionEvalTwoAurc}{0.78}

\newcommand{\MimiRandomEvalTwoAurc}{0.43}

\newcommand{\SpeechtokenizerInterventionEvalCtmNinetyMed}{0.10}

\newcommand{\SpeechtokenizerInterventionEvalRecAtFiveMed}{0.68}

\newcommand{\SpeechtokenizerRandomEvalRecAtFiveMed}{0.14}

\newcommand{\SpeechtokenizerDisplacementEvalAurc}{0.89}

\newcommand{\SpeechtokenizerEnergyEvalAurc}{0.78}

\newcommand{\SpeechtokenizerGradientEvalAurc}{0.79}

\newcommand{\SpeechtokenizerMarginEvalAurc}{0.39}

\newcommand{\SpeechtokenizerFrameBlockEvalRecAtFiveMed}{0.65}

\newcommand{\SpeechtokenizerInterventionEvalTwoAurc}{0.85}

\newcommand{\SpeechtokenizerRandomEvalTwoAurc}{0.70}

\newcommand{\DacRedundancy}{0.41}
\newcommand{\DacRedundancyCI}{[0.38,\,0.43]}
\newcommand{\DacConcentration}{0.70}
\newcommand{\DacInflRho}{0.17}
\newcommand{\DacInflN}{425}

\newcommand{\MimiRedundancy}{-0.04}
\newcommand{\MimiRedundancyCI}{[-0.07,\,-0.02]}
\newcommand{\MimiConcentration}{0.60}
\newcommand{\MimiInflRho}{0.14}

\newcommand{\SpeechtokenizerRedundancy}{0.40}
\newcommand{\SpeechtokenizerRedundancyCI}{[0.39,\,0.42]}
\newcommand{\SpeechtokenizerConcentration}{0.71}
\newcommand{\SpeechtokenizerInflRho}{0.33}
\newcommand{\SpeechtokenizerInflN}{596}

\newcommand{\DacNChangedMed}{5577}
\newcommand{\DacNFramesMed}{481}
\newcommand{\DacRefine}{+0.004}
\newcommand{\DacStageZeroAlone}{0.52}
\newcommand{\DacLaterNegFrac}{0.83}

\newcommand{\DacNGated}{466}

\newcommand{\MimiNChangedMed}{736}
\newcommand{\MimiNFramesMed}{111}
\newcommand{\MimiRefine}{+0.003}
\newcommand{\MimiStageZeroAlone}{0.54}
\newcommand{\MimiLaterNegFrac}{0.94}

\newcommand{\MimiNGated}{687}

\newcommand{\SpeechtokenizerNChangedMed}{3013}
\newcommand{\SpeechtokenizerNFramesMed}{451}
\newcommand{\SpeechtokenizerRefine}{+0.004}
\newcommand{\SpeechtokenizerStageZeroAlone}{0.97}
\newcommand{\SpeechtokenizerLaterNegFrac}{0.91}

\newcommand{\SpeechtokenizerNGated}{651}

\newcommand{\TcrBitCrush}{0.58}
\newcommand{\DamageBrown}{0.06}
\newcommand{\TcrBrown}{0.65}

\newcommand{\TcrGaussian}{0.83}

\newcommand{\DamagePgdCtc}{0.66}
\newcommand{\TcrPgdCtc}{0.89}

\newcommand{\GatedTotal}{1875}
\newcommand{\RowsTotal}{5760}

\newcommand{\AdditivityN}{1614}
\newcommand{\AdditivityCorr}{0.61}
\newcommand{\AdditivityRatio}{4.8}
\newcommand{\DacMatchedAurcDiff}{+0.17}
\newcommand{\DacMatchedAurcCI}{[+0.10,\,+0.25]}
\newcommand{\DacMatchedAurcP}{0.001}
\newcommand{\DacMatchedN}{55}
\newcommand{\DacMatchedCtmNinetyDiff}{-0.05}

\newcommand{\MimiMatchedAurcDiff}{+0.08}
\newcommand{\MimiMatchedAurcCI}{[+0.04,\,+0.11]}
\newcommand{\MimiMatchedAurcP}{0.001}
\newcommand{\MimiMatchedN}{76}
\newcommand{\MimiMatchedCtmNinetyDiff}{-0.05}

\newcommand{\SpeechtokenizerMatchedAurcDiff}{+0.02}
\newcommand{\SpeechtokenizerMatchedAurcCI}{[-0.02,\,+0.06]}
\newcommand{\SpeechtokenizerMatchedAurcP}{0.945}
\newcommand{\SpeechtokenizerMatchedN}{53}
\newcommand{\SpeechtokenizerMatchedCtmNinetyDiff}{+0.04}

\newcommand{\RegTcr}{+0.01}
\newcommand{\RegTcrP}{0.88}
\newcommand{\RegDwer}{+0.01}
\newcommand{\RegDwerP}{0.72}
\newcommand{\RegPgd}{+0.13}
\newcommand{\RegPgdP}{0.014}
\newcommand{\RegN}{1804}
\newcommand{\DacBothN}{425}
\newcommand{\DacBothInsampleRecFive}{0.77}
\newcommand{\DacBothHeldoutRecFive}{0.70}

\newcommand{\MimiBothN}{593}
\newcommand{\MimiBothInsampleRecFive}{0.81}
\newcommand{\MimiBothHeldoutRecFive}{0.65}
\newcommand{\MimiBothInsampleCtmNinety}{0.04}
\newcommand{\MimiBothHeldoutCtmNinety}{0.10}
\newcommand{\SpeechtokenizerBothN}{596}
\newcommand{\SpeechtokenizerBothInsampleRecFive}{0.80}
\newcommand{\SpeechtokenizerBothHeldoutRecFive}{0.68}

\newcommand{\DacTcrDamageRho}{0.74}
\newcommand{\MimiTcrDamageRho}{0.89}
\newcommand{\SpeechtokenizerTcrDamageRho}{0.85}
\newcommand{\NChangedMedGated}{1{,}816}
\newcommand{\DacUttRandomDiff}{+0.147}
\newcommand{\DacUttRandomCI}{[0.127,\,0.166]}

\newcommand{\MimiUttRandomDiff}{+0.325}
\newcommand{\MimiUttRandomCI}{[0.303,\,0.346]}

\newcommand{\SpeechtokenizerUttRandomDiff}{+0.157}
\newcommand{\SpeechtokenizerUttRandomCI}{[0.141,\,0.172]}

\newcommand{\DacRandomHalf}{0.94}
\newcommand{\SpeechtokenizerRandomHalf}{0.90}
}{}
\newcommand{\D}{\mathcal{D}}
\newcommand{\Rec}{\mathrm{Rec}}
\newcommand{\Loss}{\mathcal{L}}
\newcommand{\AURC}{\mathrm{AURC}}
\newcommand{\FCTM}[1]{\mathrm{F\text{-}CTM}_{#1}}
\let\OLDthebibliography\thebibliography
\renewcommand\thebibliography[1]{\OLDthebibliography{#1}\setlength{\itemsep}{0pt}\setlength{\parskip}{0pt}\setlength{\parsep}{0pt}\setlength{\topsep}{0pt}}

\title{Not All Token Flips Matter: Measuring Functional Fragility of Neural Speech Tokenizers}

\name{
\begin{tabular}{@{}c@{}}
Mohammad Khalooei$^{1,2}$\hspace{0.8em}
Mohammad Sabokrou$^{3,4}$
\end{tabular}
}

\address{
\small
\begin{tabular}{@{}c@{}}
$^{1}$Sharif University of Technology, Iran \hspace{0.3em}
$^{2}$Amirkabir University of Technology, Iran\\
$^{3}$New Uzbekistan University, Uzbekistan \hspace{0.3em}
$^{4}$Okinawa Institute of Science and Technology, Japan\\
\texttt{mohammad.khalooei@sharif.edu}
\end{tabular}
}

\begin{document}
\ninept
\maketitle

\begin{abstract}
Small perturbations flip many, often most, tokens of discrete speech tokenizers. Do those flips matter downstream? We propose \emph{functional critical token mass} (F-CTM), an oracle counterfactual protocol that restores subsets of the changed token cells to their clean values, re-decodes, and measures the recovered share of a downstream automatic speech recognition (ASR) loss gap. The changed set is never subsampled, so full restoration recovers the gap by construction. Cells are ranked with one recognizer and scored with two held-out ones, which reduces the winner's-curse inflation of in-sample attribution; we derive and test its dependence on noise and gap. On LibriSpeech with DAC, Mimi and SpeechTokenizer under Gaussian, colored, real, codec and CTC-PGD corruptions, mean token change rate is 0.47--0.99 per tokenizer and condition, while 6\% to 66\% of transcripts are damaged, depending on corruption type. On damaged utterances, the top-ranked 5\% of changed cells recovers a median 64--70\% of the gap, against 1--18\% for a random 5\%; the first quantizer stage alone recovers half or more, and stage order or codeword displacement recovers most of the oracle curve without a decode. After severity matching, adversarial damage is modestly more concentrated than Gaussian noise on two of three codecs. Code and per-utterance results are released.\footnote{\url{https://github.com/khalooei/CTM-Speech}}

\end{abstract}


\section{Introduction}
\label{sec:intro}
Neural speech tokenizers such as DAC~\cite{kumar2023dac}, Mimi~\cite{defossez2024moshi} and SpeechTokenizer~\cite{zhang2024speechtokenizer} turn waveforms into residual-vector-quantized (RVQ) code matrices consumed by speech language models~\cite{borsos2023audiolm}. These matrices are \emph{unstable}: acoustically negligible perturbations change a large share of the tokens, measured by token change rate (TCR) or unit edit distance (UED)~\cite{stabletoken2026iclr,wu2024codecsuperb}, and robust tokenizers are trained to reduce that share~\cite{stabletoken2026iclr,wagner2026pint}. Benchmarks score codebook stability alongside downstream tasks~\cite{mousavi2024dasb,deng2025codecbench,mousavi2025survey}, and codec robustness has been probed against noise and RVQ depth~\cite{tseng2025probing,prescott2026tradeoffs}. Two observations motivate us directly: adversarially induced codebook changes correlate with transcription error at the utterance level~\cite{prescott2026tradeoffs}, and lower UED after token enhancement does not reliably lower word error rate (WER)~\cite{ashihara2026frontend}. Both concern aggregate counts: token changes can correlate with errors across utterances even when reducing their number fails to improve a particular transcript, and neither result says \emph{which} changed tokens carry the failure. Token-level attribution exists for text~\cite{sundararajan2017ig}, for audio attack budgets~\cite{fang2026sparse} and for attribute probing~\cite{sadok2025interpretability}; codec-robust attacks are crafted in the latent space~\cite{roh2026codecattack}. We know of no counterfactual, decode-and-re-score attribution of downstream damage to individual changed cells, nor of a treatment of its selection bias.

\begin{figure}[t]
\centering
\resizebox{\columnwidth}{!}{%
\begin{tikzpicture}[font=\scriptsize, node distance=2.5mm and 3mm,
  box/.style={draw, rounded corners=1pt, minimum height=4.5mm, inner sep=2pt, align=center},
  arr/.style={-{Latex[length=1.4mm]}, thick}]
\node[box] (x) {clean $x$};
\node[box, below=of x] (xp) {corrupted $x'$};
\node[box, right=of x] (Z) {$Z$};
\node[box, right=of xp] (Zp) {$Z'$};
\node[box, right=6mm of $(Z)!0.5!(Zp)$, fill=gray!10] (D) {changed set $\D$};
\node[box, right=of D, fill=red!8] (rank) {rank $\D$: frames$\to$cells\\(wav2vec2-base)};
\node[box, below=of rank, fill=blue!8] (score) {score prefixes $Z'(S_k)\to g\to\Loss$\\(HuBERT-L / w2v2-L)};
\node[box, right=of rank] (curve) {curve\\$\AURC$, $\FCTM{\alpha}$};
\draw[arr] (x) -- (Z); \draw[arr] (xp) -- (Zp); \draw[arr] (Z) -- (D); \draw[arr] (Zp) -- (D);
\draw[arr] (D) -- (rank); \draw[arr] (D) |- (score); \draw[arr] (rank) -- (curve); \draw[arr] (score) -| (curve);
\end{tikzpicture}}
\vspace{-2mm}
\caption{Held-out F-CTM: ranking and scoring use different recognizers; every ranking permutes all of $\D$, so the curve ends at 1.}
\label{fig:protocol}
\vspace{-3mm}
\end{figure}
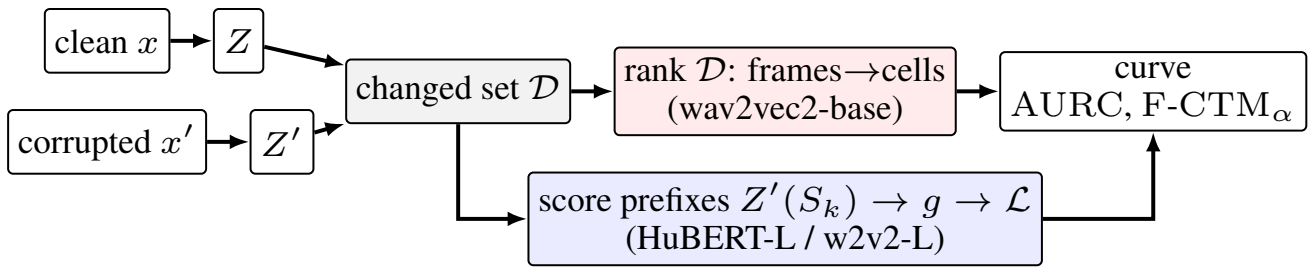

We ask how much of the damage is attributable to how many of the changed cells, and whether that can be predicted without an oracle. Our protocol (Fig.~\ref{fig:protocol}) restores a subset $S$ of the changed cells $\D$ to their clean values, decodes the resulting sequence, and measures the \emph{recovery} $\Rec(S)$, the fraction of the corruption-induced loss increase that is removed. Restoring every changed cell recreates the clean sequence, so $\Rec(\D)=1$. Given a ranking of $\D$, the \emph{functional critical token mass} $\FCTM{\alpha}$ is the smallest tested fraction from its top that reaches recovery $\alpha$, and AURC is the area under the curve of recovery against restored fraction. Our preliminary protocol ranked only a random 48-cell subset of $\D$ (median $|\D|=\NChangedMedGated$ on damaged rows): omitting changed cells can prevent full recovery, and scoring with the ranking recognizer adds selection bias. Our contributions:
\begin{itemize}\setlength{\itemsep}{0pt}
\item \textbf{Held-out hierarchical F-CTM, with theory.} Every ranking permutes all of $\D$; influence is measured per frame, then per cell, by a surrogate recognizer, and curves are scored by two held-out recognizers. We give the reference values of AURC under additivity, a closed-form approximation of the winner's-curse bias, and an empirical test of its prediction.
\item \textbf{Instability is not fragility.} Mean TCR is $\ge0.47$ for every codec and condition, including ones that leave over 90\% of transcripts intact; it rises with damage within a codec, but neither TCR nor $\Delta$WER predicts its concentration.
\item \textbf{Concentration and its structure.} On damaged utterances the oracle-ranked 5\% of changed cells recovers a median 64--70\% of the loss gap and the first RVQ stage alone half or more. Frame-level ranking gives nearly the full AURC; cell-level refinement helps at small budgets.
\item \textbf{Proxies and matched attacks.} Stage order and codeword displacement recover most of the oracle curve without a decode. After severity matching, CTC-PGD damage is modestly more concentrated than Gaussian noise on two of three codecs.
\end{itemize}

\section{Functional critical token mass}
\label{sec:method}
\subsection{Definitions}
A tokenizer maps $x$ to codes $Z\in\{1,\dots,K\}^{Q\times T}$ ($Q$ RVQ stages, $T$ frames) and decodes $\hat x=g(Z)$. For a corrupted $x'$ with codes $Z'$ of the same length (otherwise only UED is reported), the changed set is $\D=\{(q,t):Z_{q,t}\neq Z'_{q,t}\}$ and TCR $=|\D|/QT$. For a downstream loss $\Loss$ on decoded audio, $\Loss_{\mathrm{clean}}=\Loss(g(Z))$, $\Loss_{\mathrm{corr}}=\Loss(g(Z'))$, and for $S\subseteq\D$ the hybrid $Z'(S)$ takes clean values on $S$. Its \emph{recovery} is
\begin{equation}
\Rec(S)=\frac{\Loss_{\mathrm{corr}}-\Loss(g(Z'(S)))}{\Loss_{\mathrm{corr}}-\Loss_{\mathrm{clean}}},
\label{eq:rec}
\end{equation}
so $\Rec(\emptyset)=0$ and $\Rec(\D)=1$ because $Z'(\D)=Z$; recovery is not clipped and need not be monotone. For a ranking $\pi$ of $\D$ with prefixes $S_k(\pi)$, the recovery curve is $k/|\D|\mapsto\Rec(S_k(\pi))$ and $\FCTM{\alpha}(\pi)=\min\{k/|\D|:\Rec(S_k(\pi))\ge\alpha\}$ over the tested prefix sizes $k$, which include $|\D|$, so it always exists. We report $\FCTM{50/80/90}$, recovery at fixed budgets ($\Rec@5\%$), and the area under the recovery curve clipped to $[0,1]$ ($\AURC$), which needs no threshold. $\FCTM{\alpha}(\pi)$ upper-bounds the minimal critical mass; we never claim the combinatorial minimum.

\subsection{Held-out hierarchical oracle ranking}
\label{sec:hier}
Single-cell influence for all of $\D$ costs $|\D|$ decodes per row, so we exploit frame structure. With $F$ the set of changed frames, \emph{frame influence} restores all changed cells at $t$: $I_t=\Loss^{r}_{\mathrm{corr}}-\Loss^{r}(g(Z'(\D_t)))$ ($|F|\le T$ decodes); inside the $M=16$ most influential frames each changed cell is restored alone ($\le256$ decodes). The oracle ranking lists refined cells by influence, then the remaining frames by frame influence with cells in stage order: a permutation of $\D$ for $O(T+MQ)$ decodes. The superscript $r$ marks the \emph{ranking scorer}, a wav2vec2-base Connectionist Temporal Classification (CTC) recognizer~\cite{baevski2020wav2vec2} that is also the adversarial surrogate. Curves are scored by \emph{held-out} recognizers that took no part in ranking or attack: HuBERT-large~\cite{hsu2021hubert} (primary) and wav2vec2-large-lv60 (secondary), both CTC models fine-tuned on LibriSpeech, like the ranker, so held-out does not mean fully independent (Sec.~\ref{sec:theory}); the loss is the per-token CTC negative log-likelihood of the reference transcript~\cite{graves2006ctc}.

\subsection{Baselines and gating}
Rankings needing no counterfactual decode: \emph{random} (two seeds, the permutation null); \emph{RVQ-early} (stage, then time); \emph{codeword displacement} $\|\phi_q(Z_{q,t})-\phi_q(Z'_{q,t})\|_2$, with $\phi_q$ the codebook embedding followed by the stage's output projection, so it lives in the decoder's input space; \emph{VQ margin} (runner-up minus nearest distance of the clean residual, normalized by the codebook's mean nearest-neighbor spacing, smallest first); \emph{gradient$\times\Delta$}, the first-order estimate $-\langle\nabla_z\Loss^{r},\phi_q(Z_{q,t})-\phi_q(Z'_{q,t})\rangle$ through the decoder~\cite{sundararajan2017ig}; and \emph{perturbation energy} (frames by the energy of $x'-x$). We also report the frame-only oracle. A row (utterance, codec, condition) is \emph{gated}, i.e.\ enters the curve analysis, when HuBERT's transcript of the corrupted reconstruction is worse than that of the clean one (WER or character error rate, CER) and its loss gap is positive; the \emph{damage rate} of a condition is reported next to TCR. All rankings are evaluated on identical rows over a log-spaced prefix grid (Fibonacci counts plus fixed fractions, about 30 points), and all comparisons are paired per row.

\section{A theoretical view of recovery curves}
\label{sec:theory}
\begin{figure}[t]
\centering
\includegraphics[width=0.92\columnwidth]{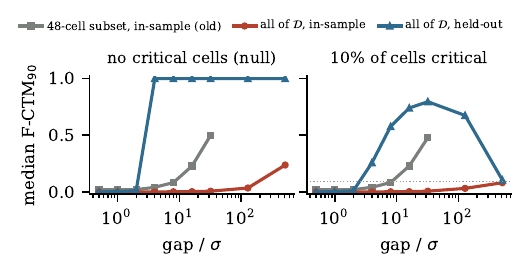}
\vspace{-5mm}
\caption{Monte Carlo ($n=1500$ cells, additive model): at small gaps, in-sample scoring reports $\FCTM{90}\approx0$ whether or not any cell matters. With independent noise, held-out scoring returns 1 under the null once the gap exceeds a few $\sigma$, and approaches the true critical mass (dotted) once the per-cell signal exceeds the noise.}
\label{fig:theory}
\vspace{-2mm}
\end{figure}
\begin{table*}[t]
\centering\scriptsize
\setlength{\tabcolsep}{5pt}
\begin{tabular}{llrrrrrrr}
\toprule
Codec & Family & $n_{\text{gated}}$ & dmg & TCR & $\Delta$WER & AURC$_{\text{orc}}$ & AURC$_{\text{rnd}}$ & $\FCTM{90}$ \\
\midrule
DAC & Gaussian & 87 & 0.19 & 0.92 & 0.019 & \textbf{0.74} & 0.57 & 0.10 (0.00--0.36) \\
 & Colored & 9 & 0.04 & 0.84 & 0.002 & \textbf{0.73} & 0.60 & 0.02 (0.01--0.07) \\
 & Codec/quant. & 18 & 0.06 & 0.86 & 0.002 & \textbf{0.54} & 0.48 & 0.16 (0.01--0.95) \\
 & Real noise & 46 & 0.14 & 0.78 & 0.012 & \textbf{0.85} & 0.70 & 0.03 (0.00--0.19) \\
 & CTC-PGD & 306 & 0.64 & 0.96 & 0.195 & \textbf{0.91} & 0.76 & 0.09 (0.01--0.18) \\
\midrule
Mimi & Gaussian & 176 & 0.39 & 0.79 & 0.084 & \textbf{0.75} & 0.38 & 0.19 (0.01--0.50) \\
 & Colored & 33 & 0.15 & 0.62 & 0.012 & \textbf{0.78} & 0.45 & 0.03 (0.01--0.16) \\
 & Codec/quant. & 49 & 0.16 & 0.63 & 0.009 & \textbf{0.75} & 0.49 & 0.05 (0.01--0.30) \\
 & Real noise & 115 & 0.33 & 0.69 & 0.039 & \textbf{0.80} & 0.48 & 0.05 (0.01--0.24) \\
 & CTC-PGD & 314 & 0.67 & 0.87 & 0.189 & \textbf{0.84} & 0.53 & 0.15 (0.02--0.40) \\
\midrule
SpeechTok. & Gaussian & 180 & 0.39 & 0.78 & 0.103 & \textbf{0.83} & 0.70 & 0.15 (0.01--0.37) \\
 & Colored & 16 & 0.08 & 0.72 & -0.001 & \textbf{0.77} & 0.63 & 0.18 (0.00--0.55) \\
 & Codec/quant. & 31 & 0.10 & 0.68 & -0.002 & \textbf{0.72} & 0.53 & 0.05 (0.01--0.50) \\
 & Real noise & 105 & 0.31 & 0.72 & 0.041 & \textbf{0.88} & 0.68 & 0.03 (0.00--0.19) \\
 & CTC-PGD & 319 & 0.67 & 0.83 & 0.212 & \textbf{0.89} & 0.73 & 0.10 (0.02--0.30) \\
\bottomrule
\end{tabular}
\caption{Results by corruption family (held-out scorer). $n_{\text{gated}}$: gated rows resolved by HuBERT; dmg: fraction of utterances with transcript damage; TCR and $\Delta$WER over all rows; AURC over the $n_{\text{gated}}$ rows; $\FCTM{90}$ median (interquartile range, IQR) for the oracle ranking.}
\label{tab:main}
\end{table*}
\begin{table}[t]
\centering\scriptsize
\setlength{\tabcolsep}{4pt}
\begin{tabular}{lccc}
\toprule
Ranking & DAC & Mimi & SpeechTok. \\
\midrule
Random & 0.70 [0.69,\,0.72] & 0.48 [0.46,\,0.49] & 0.70 [0.69,\,0.71] \\
Perturbation energy & 0.79 [0.77,\,0.80] & 0.67 [0.66,\,0.69] & 0.78 [0.77,\,0.79] \\
RVQ-early & \textbf{0.83 [0.82,\,0.85]} & 0.68 [0.67,\,0.70] & 0.87 [0.85,\,0.88] \\
VQ margin & 0.70 [0.69,\,0.72] & 0.38 [0.37,\,0.40] & 0.39 [0.37,\,0.41] \\
Codeword displacement & 0.76 [0.75,\,0.78] & \textbf{0.72 [0.71,\,0.73]} & \textbf{0.89 [0.88,\,0.90]} \\
Gradient$\times\Delta$ & 0.72 [0.70,\,0.75] & 0.51 [0.49,\,0.53] & 0.79 [0.77,\,0.81] \\
Oracle, frame only & 0.85 [0.83,\,0.86] & 0.80 [0.78,\,0.81] & 0.85 [0.84,\,0.87] \\
Oracle, frame$\to$cell & 0.85 [0.83,\,0.87] & 0.80 [0.79,\,0.82] & 0.86 [0.84,\,0.87] \\
\midrule
$n$ (gated rows) & 466 & 687 & 651 \\
\bottomrule
\end{tabular}
\caption{Ranking ablation: mean held-out AURC [95\% confidence interval, CI] on identical gated rows; bold: best oracle-free ranking.}
\label{tab:rank}
\end{table}
\begin{figure}[!t]
\centering
\includegraphics[width=0.62\columnwidth]{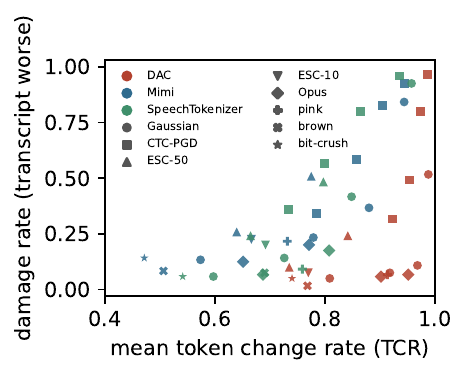}
\vspace{-5mm}\caption{Mean TCR against damage rate per (codec, condition).}\vspace{-5mm}
\label{fig:tcr}
\end{figure}
\begin{figure*}[t]
\centering
\includegraphics[width=\textwidth]{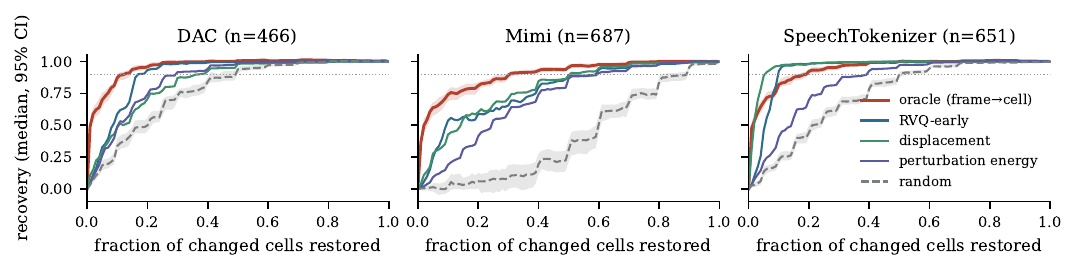}
\vspace{-5mm}
\caption{Held-out (HuBERT-large) recovery on gated, resolved rows: medians, 95\% bootstrap bands for oracle and random; dotted: $\alpha=0.9$.}
\label{fig:rec}
\vspace{-5mm}
\end{figure*}
\begin{figure*}[t]
\centering
\includegraphics[width=\textwidth]{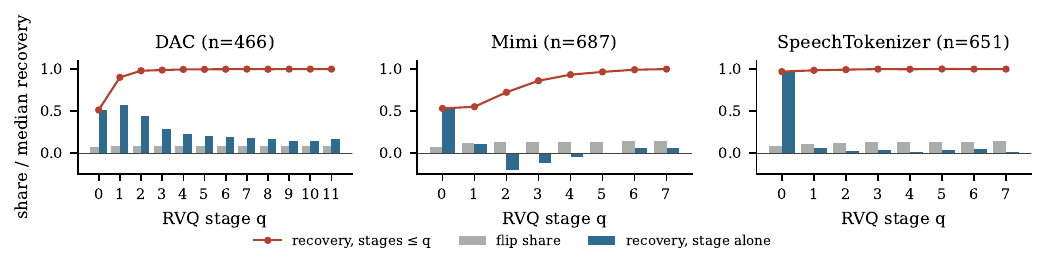}
\vspace{-5mm}
\caption{Per RVQ stage: share of flipped cells (grey); median held-out recovery with only stage $q$ (blue) or stages $\le q$ (red) restored.}
\label{fig:stage}
\vspace{-5mm}
\end{figure*}

Three facts guide the reading of recovery curves (proofs in the supplement).
\textbf{Additive reference.} If restoring $S$ changes the loss by $\sum_{i\in S}w_i$ with $w_i\ge0$ summing to the gap, a uniformly random ordering has $\mathbb{E}[\Rec(S_k)]=k/|\D|$, so $\AURC_{\text{rand}}=\tfrac12$ exactly, and the oracle curve (decreasing $w_i$) is a Lorenz-type curve with $\AURC_{\text{oracle}}=(1+G)/2$, $G$ the Gini coefficient of the weights. Hence the \emph{redundancy index} $R=2\,\AURC_{\text{rand}}-1$ is zero under additivity, positive under diminishing returns (a random half of $\D$ recovers more than half of the gap on average) and negative under synergy, and is estimated without any ranking; the \emph{concentration} $2\,\AURC_{\text{oracle}}-1$ equals the Gini of cell weights only under additivity. With interactions, AURC simply summarizes recovery along the chosen ranking, and ``oracle beats random'' mixes inequality and interaction.
\textbf{Selection bias.} Let influences be measured as $w_i+e_i$ with noise of scale $\sigma$. If the curve is scored by the same measurements, the in-sample recovery of the top-$k$ cells under the null $w\equiv0$ (no cell matters) is $\mathbb{E}[\text{top-}k\text{ sum}]/\text{gap}\approx k\sigma\,\varphi(\Phi^{-1}(1-k/n))/(k/n)/\text{gap}$, which exceeds $0.9$ for $k=1$ whenever $\text{gap}\lesssim\sigma\sqrt{2\ln n}/0.9$: pure noise can yield $\FCTM{90}\approx1/|\D|$, and truncating $\D$ to 48 random cells also drops the anchor $\Rec(\D)=1$ (Fig.~\ref{fig:theory}). If a held-out scorer's errors have mean zero and are independent of the selection, $\Rec_{\text{eval}}(S_k)$ is unbiased for the recovery of the selected set. Our recognizers share CTC and LibriSpeech, so held-out scoring reduces selection bias but need not eliminate it. The in-sample bias should grow with $\sigma\sqrt{2\ln|F|}/\text{gap}$, which we test.
\textbf{Resolution.} Recovery divides by the gap, so a scorer resolves a row only when its gap exceeds its own numerical noise; we measure that noise per row from the $k=0$ and $k=|\D|$ curve points (same codes, different decode batches) and require a ratio above ten.

\section{Experimental setup}
\label{sec:setup}
\textbf{Data and corruptions.} 120 LibriSpeech test-clean utterances~\cite{panayotov2015librispeech} (16\,kHz) under sixteen conditions: Gaussian noise at 35/25/15/5\,dB signal-to-noise ratio (SNR), pink (22\,dB) and brown (16\,dB) noise, 10-bit crush, ESC-50 real noise~\cite{piczak2015esc} at 16 and 8\,dB and ESC-10 at 16\,dB, real Opus~\cite{valin2012opus} round trips at 16/8\,kbit/s (ffmpeg, lag-aligned), and CTC-PGD, Projected Gradient Descent (PGD)~\cite{madry2018pgd} against wav2vec2-base's CTC loss, with $\ell_\infty$ budgets $\epsilon$ of $0.005$, $0.01$, $0.02$ and $0.04$ (20--30 steps; 26 to 7\,dB SNR). Each corrupted waveform is generated once per (utterance, condition) from a hashed seed and reused for every tokenizer. \textbf{Tokenizers.} DAC 16\,kHz (12 stages, 50\,Hz)~\cite{kumar2023dac}, Mimi (8 stages, 12.5\,Hz; stage~0 is the distilled semantic codebook)~\cite{defossez2024moshi}, SpeechTokenizer (8 stages, 50\,Hz)~\cite{zhang2024speechtokenizer}, official checkpoints; hybrid decodes of one utterance share a length, so batches are scored exactly. \textbf{Statistics.} Means carry row-bootstrap 95\% CIs (2\,000 resamples), thresholded quantities medians and IQRs. Conditions of one utterance are dependent, so oracle$-$random differences are bootstrapped and sign-flipped by whole utterance; adversarial-vs-natural comparisons match, within each utterance, the PGD and Gaussian conditions closest in standardized (TCR, $\Delta$WER) under a 0.5\,SD caliper and are Holm-corrected over six tests; a sensitivity ordinary least squares (OLS) regression uses utterance-clustered standard errors.

\section{Results}
\label{sec:results}
\subsection{Instability is not fragility}
Table~\ref{tab:main} and Fig.~\ref{fig:tcr} summarize all \RowsTotal{} rows. Every corruption type flips most cells on average: mean TCR is \TcrBitCrush{} for 10-bit crush and \TcrBrown{} for brown noise, conditions that leave over 90\% of transcripts intact, and \TcrGaussian{} and \TcrPgdCtc{} for Gaussian noise and PGD. The damage rate, the fraction of utterances whose held-out transcript gets worse, spans \DamageBrown{} (brown) to \DamagePgdCtc{} (PGD). Within a codec TCR rises with damage (Spearman \DacTcrDamageRho{}/\MimiTcrDamageRho{}/\SpeechtokenizerTcrDamageRho{} over the 16 conditions), but similar TCRs hide very different damage (Fig.~\ref{fig:tcr}), and a count cannot say which flips are responsible. Under the regression of Sec.~\ref{sec:setup} on the \RegN{} gated rows, neither TCR ($\RegTcr$, $p=\RegTcrP$) nor $\Delta$WER ($\RegDwer$, $p=\RegDwerP$) significantly predicts the oracle AURC once corruption type and codec are held fixed.

\subsection{Functional damage is concentrated}
Recovery is analyzed only on eligible rows: \GatedTotal{} of \RowsTotal{} pass the gate (worse transcript, positive gap), and \DacNGated{}, \MimiNGated{} and \SpeechtokenizerNGated{} of these (DAC, Mimi, SpeechTokenizer) have a HuBERT gap large enough to resolve (ten times the numerical noise). The results below are conditional on such damage (Fig.~\ref{fig:rec}). Restoring the oracle-ranked top 5\% of changed cells recovers a median 64--70\% of the loss gap on every codec (\DacInterventionEvalRecAtFiveMed{}/\MimiInterventionEvalRecAtFiveMed{}/\SpeechtokenizerInterventionEvalRecAtFiveMed{}); a random 5\% recovers far less, unevenly (\DacRandomEvalRecAtFiveMed{} for DAC, only \MimiRandomEvalRecAtFiveMed{} for Mimi, \SpeechtokenizerRandomEvalRecAtFiveMed{} for SpeechTokenizer). The median $\FCTM{90}$ is \DacInterventionEvalCtmNinetyMed{}--\SpeechtokenizerInterventionEvalCtmNinetyMed{} for the oracle, but \DacRandomEvalCtmNinetyMed{} (DAC) to \MimiRandomEvalCtmNinetyMed{} (Mimi) for random. Paired AURC differences oracle$-$random are $\DacUttRandomDiff$ $\DacUttRandomCI$, $\MimiUttRandomDiff$ $\MimiUttRandomCI$ and $\SpeechtokenizerUttRandomDiff$ $\SpeechtokenizerUttRandomCI$ (utterance-level bootstrap CIs; utterance-level sign-flip $p<0.001$ each), and the second held-out recognizer agrees (\DacInterventionEvalTwoAurc{} vs \DacRandomEvalTwoAurc{}, \MimiInterventionEvalTwoAurc{} vs \MimiRandomEvalTwoAurc{}, \SpeechtokenizerInterventionEvalTwoAurc{} vs \SpeechtokenizerRandomEvalTwoAurc{}).

The redundancy index is $R=\DacRedundancy$ $\DacRedundancyCI$ for DAC and $\SpeechtokenizerRedundancy$ $\SpeechtokenizerRedundancyCI$ for SpeechTokenizer, i.e.\ strong diminishing returns (a random half of $\D$ recovers a median \DacRandomHalf{} and \SpeechtokenizerRandomHalf{} of the gap), but $\MimiRedundancy$ $\MimiRedundancyCI$ for Mimi, whose 12.5\,Hz cells are close to additive. The oracle concentration $2\,\AURC-1$ is \DacConcentration{}/\MimiConcentration{}/\SpeechtokenizerConcentration{}, high for all three, but with such interactions not a Gini of cell weights. The sum of the single-cell influences of the refined prefix overshoots the jointly measured recovery by a median factor of \AdditivityRatio{} ($n=\AdditivityN$, $r=\AdditivityCorr$): critical cells are individually influential \emph{and} mutually redundant, which is why random ordering helps on DAC and SpeechTokenizer but hardly on Mimi.

\subsection{Selection bias, measured}
Scoring the oracle curve with the ranker instead of a held-out recognizer (figure in the supplement) inflates median recovery at a 5\% budget from \DacBothHeldoutRecFive{}/\MimiBothHeldoutRecFive{}/\SpeechtokenizerBothHeldoutRecFive{} to \DacBothInsampleRecFive{}/\MimiBothInsampleRecFive{}/\SpeechtokenizerBothInsampleRecFive{} on the rows both scorers resolve ($n=\DacBothN{}/\MimiBothN{}/\SpeechtokenizerBothN{}$), and turns Mimi's $\FCTM{90}$ from \MimiBothHeldoutCtmNinety{} to \MimiBothInsampleCtmNinety{}. The inflation grows with the predicted term $\sigma\sqrt{2\ln|F|}/\text{gap}$ of Sec.~\ref{sec:theory} (Spearman $\rho=\MimiInflRho$--\SpeechtokenizerInflRho{}, DAC \DacInflRho{}; all $p<0.001$, $n=\DacInflN$--\SpeechtokenizerInflN{}), with $\sigma$ estimated per row from the negative half of the frame influences.

\subsection{Where the critical cells are}
The coarse stages carry the function (Fig.~\ref{fig:stage}): restoring stage~0 alone recovers a median \DacStageZeroAlone{} (DAC), \MimiStageZeroAlone{} (Mimi) and \SpeechtokenizerStageZeroAlone{} (SpeechTokenizer, whose stage~0 is distilled from HuBERT) of the gap with only 7--8\% of the flips. Later stages alone are often harmful: in \DacLaterNegFrac{}/\MimiLaterNegFrac{}/\SpeechtokenizerLaterNegFrac{} of rows at least one later stage has negative recovery on its own, as a clean fine residual on a corrupted coarse code is inconsistent. Restoring stages in order (the RVQ-early ranking) reaches 90\% recovery within two stages on DAC and one on SpeechTokenizer, but needs five on Mimi, where acoustic stages 2--4 alone are counterproductive. Along time, the median \DacNChangedMed{}/\MimiNChangedMed{}/\SpeechtokenizerNChangedMed{} changed cells lie in \DacNFramesMed{}/\MimiNFramesMed{}/\SpeechtokenizerNFramesMed{} frames. Refining cells within the top 16 frames adds only $\DacRefine$/$\MimiRefine$/$\SpeechtokenizerRefine$ mean AURC over the frame-only oracle, but it raises median recovery at the 5\% budget from \DacFrameBlockEvalRecAtFiveMed{}/\MimiFrameBlockEvalRecAtFiveMed{}/\SpeechtokenizerFrameBlockEvalRecAtFiveMed{} to \DacInterventionEvalRecAtFiveMed{}/\MimiInterventionEvalRecAtFiveMed{}/\SpeechtokenizerInterventionEvalRecAtFiveMed{}: frames capture most of the curve, and cells matter at small budgets, above all on Mimi.

\subsection{Oracle-free rankings}
Table~\ref{tab:rank} compares rankings on identical rows. RVQ-early is within 0.03 AURC of the oracle on DAC (\DacRvqEarlyEvalAurc{} vs \DacInterventionEvalAurc{}) and SpeechTokenizer; projected codeword displacement matches the oracle on SpeechTokenizer (\SpeechtokenizerDisplacementEvalAurc{}) and is the best proxy on Mimi (\MimiDisplacementEvalAurc{} vs oracle \MimiInterventionEvalAurc{}), where the semantic/acoustic split defeats stage order. Perturbation energy, which needs no tokenizer, is a useful frame heuristic (\DacEnergyEvalAurc{}/\MimiEnergyEvalAurc{}/\SpeechtokenizerEnergyEvalAurc{}). Gradient$\times\Delta$ saliency is unreliable (\DacGradientEvalAurc{}/\MimiGradientEvalAurc{}/\SpeechtokenizerGradientEvalAurc{}) and the clean VQ margin is at or below random (\DacMarginEvalAurc{}/\MimiMarginEvalAurc{}/\SpeechtokenizerMarginEvalAurc{}): cells near a decision boundary flip easily but need not matter. A proxy can beat the oracle, whose order comes from noisy single restorations and is not a minimal set.

\subsection{Adversarial versus natural corruption}
On the matched pairs of Sec.~\ref{sec:setup} (\DacMatchedN{}/\MimiMatchedN{}/\SpeechtokenizerMatchedN{}), PGD damage is more concentrated in AURC on DAC ($\DacMatchedAurcDiff$ $\DacMatchedAurcCI$, Holm $p=\DacMatchedAurcP$) and Mimi ($\MimiMatchedAurcDiff$ $\MimiMatchedAurcCI$, $p=\MimiMatchedAurcP$) but not on SpeechTokenizer ($\SpeechtokenizerMatchedAurcDiff$ $\SpeechtokenizerMatchedAurcCI$, $p=\SpeechtokenizerMatchedAurcP$), while $\FCTM{90}$ does not differ on any codec ($\DacMatchedCtmNinetyDiff$, $\MimiMatchedCtmNinetyDiff$, $\SpeechtokenizerMatchedCtmNinetyDiff$; all Holm $p\ge0.5$). The PGD coefficient of the regression agrees ($\RegPgd$, $p=\RegPgdP$). The effect is thus a codec-dependent shift of the whole curve, not a smaller critical set.

\section{Conclusion}
\label{sec:conclusion}
F-CTM separates how many tokens change from how many changes matter: on three RVQ tokenizers, functional damage is concentrated, follows the RVQ hierarchy, and is largely captured by stage order and codeword displacement without an oracle. \textbf{Generalization.} Oracle beats random on LibriSpeech test-other (AURC $0.62$--$0.91$ vs $0.32$--$0.73$), FLEURS, real noise and four further tokenizers (supplement; WavTokenizer only partly). Limitations: the downstream function is CTC ASR on reconstructed audio; ranker and scorers share CTC and LibriSpeech, so selection bias is reduced, not excluded; the oracle uses clean tokens (a measurement, not a defense); all recovery results are conditional on measurable damage.

\vfill\pagebreak
\bibliographystyle{IEEEbib}
\bibliography{refs}

\clearpage
\appendix
\twocolumn[{\begin{center}\Large\bfseries Supplementary material\end{center}\vspace{0.5em}}]

\section{Proofs for Section 3}

\textbf{Setting.} Cells $i=1,\dots,n$ ($n=|\D|$) with weights $w_i\ge0$, $\sum_i w_i=\Delta$ (the loss gap). Under the additive model, restoring $S$ reduces the loss by $\sum_{i\in S}w_i$, so $\Rec(S)=\sum_{i\in S}w_i/\Delta$. The recovery curve of an ordering $\pi$ is $r_\pi(k)=\Rec(S_k(\pi))$ evaluated at $k=0,\dots,n$, and $\AURC_\pi=\frac1n\sum_{k=1}^{n}\tfrac12\big(r_\pi(k-1)+r_\pi(k)\big)$ (trapezoid on the fraction axis; the continuous-grid version in the paper converges to this as the grid is refined).

\textbf{Proposition 1 (random ordering).} For $\pi$ uniform over permutations, $\mathbb{E}[r_\pi(k)]=k/n$ and $\mathbb{E}[\AURC_\pi]=\tfrac12$.

\emph{Proof.} Each cell is in the first $k$ positions with probability $k/n$, so $\mathbb{E}[\sum_{i\in S_k}w_i]=\frac kn\Delta$ by linearity. Averaging the trapezoids of the line $k/n$ gives $\tfrac12$. $\square$

Hence $R=2\,\AURC_{\text{rand}}-1$ has expectation zero under additivity (for the unclipped curve; the reported AURC clips recovery to $[0,1]$). If restoration has diminishing returns ($f$ submodular, i.e., cells are redundant), then $k\mapsto\mathbb{E}[f(S_k)]$ is concave with $f(\emptyset)=0$ and $f(\D)=\Delta$, so a random $k$-subset recovers at least $\frac kn\Delta$ on average and $R\ge0$; the reverse holds under synergy (supermodular $f$). This holds for any set function $f$ with $f(\D)=\Delta$ by the same symmetry argument applied to $\mathbb{E}[f(S_k)]$ over uniformly random $k$-subsets: $R=0$ iff $\frac1n\sum_k\mathbb{E}[f(S_k)]=\Delta/2$, which the additive case satisfies exactly.

\textbf{Proposition 2 (oracle ordering).} Let $\pi^\star$ sort cells by decreasing $w_i$. Then $\AURC_{\pi^\star}=\tfrac12(1+G)+O(1/n)$, where $G=\frac{2\sum_{i}i\,w_{(i)}}{n\Delta}-\frac{n+1}{n}$ is the Gini coefficient of $(w_i)$ with $w_{(1)}\le\dots\le w_{(n)}$.

\emph{Proof.} The curve $r_{\pi^\star}(k)$ against $k/n$ is the complement of the Lorenz curve $L(k/n)=\sum_{i\le k}w_{(i)}/\Delta$, namely $r_{\pi^\star}(k)=1-L(1-k/n)$. The area under $1-L(1-x)$ on $[0,1]$ equals $1-\int_0^1L$, and $G=1-2\int_0^1L$, so the area is $\tfrac12(1+G)$; the discrete trapezoid differs by $O(1/n)$. $\square$

\textbf{Proposition 3 (in-sample selection bias).} Let measured single-cell influences be $m_i=w_i+e_i$ with i.i.d.\ $e_i\sim\mathcal N(0,\sigma^2)$, let $\pi$ sort by decreasing $m_i$, and let the curve be scored with the same measurements: $\hat r(k)=\sum_{i\in S_k(\pi)}m_i/\Delta$. Under the null $w\equiv0$ (no single cell carries weight; $\Delta>0$ is the jointly measured gap, which the model takes as given, so any recovery the curve reports is noise),
\[
\mathbb{E}[\hat r(k)]=\frac{\sigma}{\Delta}\,\mathbb{E}\Big[\sum_{j=1}^{k}Z_{(n+1-j)}\Big]\;\approx\;\frac{k\,\sigma}{\Delta}\cdot\frac{\varphi(\Phi^{-1}(1-k/n))}{k/n},
\]
where $Z_{(j)}$ are the order statistics of $n$ standard normals and the approximation is the mean of the upper $k/n$ tail of $\mathcal N(0,1)$. In particular $\mathbb{E}[\hat r(1)]\approx\sigma\sqrt{2\ln n}/\Delta$, so $\FCTM{90}=1/n$ is reported whenever $\Delta\lesssim\sigma\sqrt{2\ln n}/0.9$.

\emph{Proof.} Under the null, $m_i=e_i$; the top-$k$ sum of $n$ i.i.d.\ normals has expectation $\sigma\,\mathbb{E}[\sum_{j\le k}Z_{(n+1-j)}]$, and $\mathbb{E}[Z_{(n)}]\sim\sqrt{2\ln n}$. The tail-mean approximation follows from $\mathbb{E}[Z\mid Z>q]=\varphi(q)/(1-\Phi(q))$ with $1-\Phi(q)=k/n$. $\square$

\textbf{Corollary (held-out scoring).} If the curve is scored by $\tilde r(k)=\big(\sum_{i\in S_k(\pi)}w_i+\tilde e_k\big)/\Delta$ with $\tilde e_k$ independent of $(e_i)$ and mean zero, then $\mathbb{E}[\tilde r(k)\mid\pi]=\sum_{i\in S_k(\pi)}w_i/\Delta$: the held-out curve is conditionally unbiased for the true recovery of the selected prefix. Its expectation is $0$ under the null $w\equiv0$ and $k/n$ under equal weights $w_i=\Delta/n$, so under these assumptions held-out scoring cannot manufacture concentration. The assumptions are idealized: our ranker and scorers share the CTC objective and LibriSpeech training data, so their errors may be correlated, and in practice held-out scoring reduces selection bias rather than provably removing it. The dependence of the bias on $\sigma\sqrt{2\ln n}/\Delta$ is what Section~5 tests empirically using the negative half of the frame influences to estimate $\sigma$ per row.

\textbf{Remark (subset truncation).} Replacing $\D$ by a random subset $\D_{48}$ before ranking keeps Proposition 3 intact with $n=48$ and additionally breaks the anchor $\Rec(\D)=1$, because $\Rec(\D_{48})$ is then an arbitrary number; rows whose truncated curve never crosses $\alpha$ are dropped, and the reported value collapses onto the first grid point, $1/48$ or $1/16$ of the subset depending on the grid---a spuriously small critical mass that holds regardless of whether any cell truly matters.

\section{Utterance-level resampling}
Rows of the main grid share utterances (16 conditions each), so a row bootstrap can understate
uncertainty. Resampling whole utterances with replacement, all conditions kept together, widens the intervals of the main paired
contrasts by at most 0.02 (Table~\ref{tab:cluster}), and the $p$-values flip one sign per utterance. The only interval that newly includes zero is DAC oracle$-$RVQ-early,
which the paper only describes as ``within 0.03 AURC''. Cell-level refinement (oracle $-$ frame-only oracle) adds a small AURC gain on DAC and SpeechTokenizer; on Mimi the mean gain is not distinguishable from zero, although its median recovery at the 5\% budget rises from \MimiFrameBlockEvalRecAtFiveMed{} to \MimiInterventionEvalRecAtFiveMed{}.
\begin{table}[H]
\centering
\resizebox{\columnwidth}{!}{\begin{tabular}{llrccc}
\toprule
Codec & Contrast (held-out AURC) & Mean & Row CI & Utterance CI & Utt.\ $p$ \\
\midrule
DAC ($n=466$, 116 utt.) & Oracle $-$ random & $+0.147$ & $[+0.128,+0.165]$ & $[+0.127,+0.166]$ & $<0.001$ \\
 & Oracle $-$ RVQ-early & $+0.019$ & $[+0.002,+0.036]$ & $[-0.001,+0.039]$ & $0.064$ \\
 & Displacement $-$ random & $+0.059$ & $[+0.044,+0.073]$ & $[+0.045,+0.073]$ & $<0.001$ \\
 & Oracle $-$ frame-only oracle & $+0.004$ & $[+0.003,+0.006]$ & $[+0.003,+0.006]$ & $<0.001$ \\
\midrule
Mimi ($n=687$, 118 utt.) & Oracle $-$ random & $+0.325$ & $[+0.307,+0.343]$ & $[+0.303,+0.346]$ & $<0.001$ \\
 & Oracle $-$ RVQ-early & $+0.117$ & $[+0.100,+0.135]$ & $[+0.090,+0.141]$ & $<0.001$ \\
 & Displacement $-$ random & $+0.243$ & $[+0.229,+0.259]$ & $[+0.224,+0.262]$ & $<0.001$ \\
 & Oracle $-$ frame-only oracle & $+0.003$ & $[-0.002,+0.007]$ & $[-0.003,+0.008]$ & $0.311$ \\
\midrule
SpeechTok. ($n=651$, 118 utt.) & Oracle $-$ random & $+0.157$ & $[+0.143,+0.171]$ & $[+0.141,+0.172]$ & $<0.001$ \\
 & Oracle $-$ RVQ-early & $-0.008$ & $[-0.021,+0.005]$ & $[-0.026,+0.010]$ & $0.383$ \\
 & Displacement $-$ random & $+0.190$ & $[+0.177,+0.202]$ & $[+0.176,+0.203]$ & $<0.001$ \\
 & Oracle $-$ frame-only oracle & $+0.004$ & $[+0.003,+0.005]$ & $[+0.003,+0.005]$ & $<0.001$ \\
\bottomrule
\end{tabular}
}
\caption{Mean paired held-out AURC differences with 95\% bootstrap intervals resampling rows vs.\ utterances (2\,000 resamples), and utterance-level sign-flip $p$ (10\,000 draws).}
\label{tab:cluster}
\end{table}

\section{Selection bias on the real data}
\begin{figure}[H]
\centering
\includegraphics[width=\columnwidth]{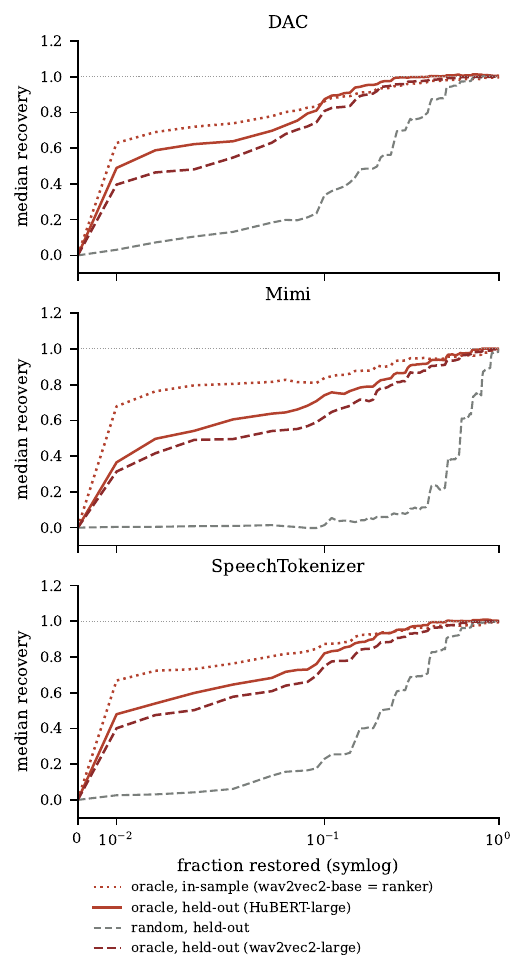}
\caption{Oracle ranking scored in-sample (dotted) versus held-out by HuBERT-large (solid) and wav2vec2-large (dashed); random held-out for reference. Symlog abscissa. Median over gated rows of the main grid.}
\end{figure}

\section{Full per-condition table (held-out scorer)}
\begin{table}[H]
\centering
\resizebox{\columnwidth}{!}{\begin{tabular}{llrrrrrrr}
\toprule
Codec & Corruption & $n$ & dmg & TCR & $\Delta$WER & AURC$_{\text{oracle}}$ & AURC$_{\text{rand}}$ & F-CTM$_{90}$ \\
\midrule
DAC & Gaussian & 87 & 0.19 & 0.92 & 0.019 & \textbf{0.74} & 0.57 & 0.10 (0.00--0.36) \\
 & Pink & 7 & 0.07 & 0.91 & 0.001 & \textbf{0.72} & 0.71 & 0.01 (0.01--0.04) \\
 & Brown & 2 & 0.02 & 0.77 & 0.003 & \textbf{0.75} & 0.23 & 0.50 (0.27--0.73) \\
 & Bit-crush & 5 & 0.05 & 0.74 & 0.000 & 0.62 & \textbf{0.63} & 0.01 (0.00--0.01) \\
 & ESC-50 & 39 & 0.17 & 0.79 & 0.016 & \textbf{0.86} & 0.69 & 0.04 (0.00--0.20) \\
 & ESC-10 & 7 & 0.07 & 0.77 & 0.004 & \textbf{0.83} & 0.75 & 0.00 (0.00--0.04) \\
 & Opus & 13 & 0.06 & 0.93 & 0.003 & \textbf{0.50} & 0.42 & 0.60 (0.05--1.00) \\
 & CTC-PGD & 306 & 0.64 & 0.96 & 0.195 & \textbf{0.91} & 0.76 & 0.09 (0.01--0.18) \\
\midrule
Mimi & Gaussian & 176 & 0.39 & 0.79 & 0.084 & \textbf{0.75} & 0.38 & 0.19 (0.01--0.50) \\
 & Pink & 24 & 0.22 & 0.73 & 0.013 & \textbf{0.80} & 0.44 & 0.04 (0.01--0.16) \\
 & Brown & 9 & 0.08 & 0.51 & 0.011 & \textbf{0.72} & 0.48 & 0.03 (0.01--0.08) \\
 & Bit-crush & 15 & 0.14 & 0.47 & 0.009 & \textbf{0.80} & 0.56 & 0.03 (0.01--0.27) \\
 & ESC-50 & 91 & 0.38 & 0.71 & 0.051 & \textbf{0.81} & 0.48 & 0.06 (0.01--0.25) \\
 & ESC-10 & 24 & 0.23 & 0.67 & 0.016 & \textbf{0.79} & 0.51 & 0.02 (0.01--0.10) \\
 & Opus & 34 & 0.16 & 0.71 & 0.009 & \textbf{0.73} & 0.46 & 0.05 (0.01--0.32) \\
 & CTC-PGD & 314 & 0.67 & 0.87 & 0.189 & \textbf{0.84} & 0.53 & 0.15 (0.02--0.40) \\
\midrule
SpeechTok. & Gaussian & 180 & 0.39 & 0.78 & 0.103 & \textbf{0.83} & 0.70 & 0.15 (0.01--0.37) \\
 & Pink & 11 & 0.09 & 0.76 & -0.003 & \textbf{0.80} & 0.65 & 0.31 (0.00--0.55) \\
 & Brown & 5 & 0.07 & 0.69 & 0.000 & \textbf{0.69} & 0.59 & 0.05 (0.00--0.50) \\
 & Bit-crush & 6 & 0.06 & 0.54 & -0.004 & \textbf{0.64} & 0.41 & 0.33 (0.03--0.75) \\
 & ESC-50 & 84 & 0.36 & 0.73 & 0.049 & \textbf{0.88} & 0.70 & 0.03 (0.00--0.15) \\
 & ESC-10 & 21 & 0.20 & 0.69 & 0.023 & \textbf{0.85} & 0.61 & 0.01 (0.00--0.60) \\
 & Opus & 25 & 0.12 & 0.75 & -0.001 & \textbf{0.74} & 0.56 & 0.04 (0.00--0.30) \\
 & CTC-PGD & 319 & 0.67 & 0.83 & 0.212 & \textbf{0.89} & 0.73 & 0.10 (0.02--0.30) \\
\bottomrule
\end{tabular}}
\caption{Per codec and corruption kind: gated and resolved rows $n$, damage rate, TCR, $\Delta$WER, oracle and random AURC, oracle $\FCTM{90}$ median (IQR). Rows with $n<10$ (DAC/Pink, DAC/Brown, DAC/Bit-crush, DAC/ESC-10, Mimi/Brown, SpeechTok./Brown, SpeechTok./Bit-crush) are shown for completeness but their CIs are not reliable at this sample size; Table~1 of the paper pools these into codec-level families with larger $n$.}
\end{table}

\section{Ranking ablation under the secondary held-out scorer and in-sample}
\begin{table}[H]
\centering
\resizebox{\columnwidth}{!}{\begin{tabular}{lccc}
\toprule
Ranking & DAC & Mimi & SpeechTok. \\
\midrule
Random & 0.69 [0.67,\,0.70] & 0.43 [0.41,\,0.45] & 0.70 [0.69,\,0.71] \\
Perturbation energy & 0.80 [0.78,\,0.81] & 0.66 [0.64,\,0.67] & 0.79 [0.77,\,0.80] \\
RVQ-early & \textbf{0.85 [0.84,\,0.86]} & 0.70 [0.68,\,0.72] & 0.89 [0.88,\,0.90] \\
VQ margin & 0.69 [0.67,\,0.71] & 0.33 [0.32,\,0.35] & 0.37 [0.35,\,0.38] \\
Codeword displacement & 0.77 [0.75,\,0.79] & \textbf{0.74 [0.72,\,0.75]} & \textbf{0.92 [0.91,\,0.93]} \\
Gradient$\times\Delta$ & 0.64 [0.61,\,0.67] & 0.42 [0.40,\,0.44] & 0.76 [0.74,\,0.78] \\
Oracle, frame only & 0.86 [0.84,\,0.87] & 0.78 [0.76,\,0.79] & 0.84 [0.83,\,0.86] \\
Oracle, frame$\to$cell & 0.86 [0.85,\,0.88] & 0.78 [0.76,\,0.79] & 0.85 [0.83,\,0.86] \\
\midrule
$n$ (gated rows) & 434 & 662 & 626 \\
\bottomrule
\end{tabular}}
\caption{Mean AURC [95\% CI] scored by wav2vec2-large.}
\end{table}
\begin{table}[H]
\centering
\resizebox{\columnwidth}{!}{\begin{tabular}{lccc}
\toprule
Ranking & DAC & Mimi & SpeechTok. \\
\midrule
Random & 0.71 [0.69,\,0.72] & 0.44 [0.42,\,0.45] & 0.66 [0.64,\,0.67] \\
Perturbation energy & 0.78 [0.76,\,0.79] & 0.61 [0.60,\,0.62] & 0.73 [0.72,\,0.74] \\
RVQ-early & \textbf{0.88 [0.86,\,0.88]} & 0.67 [0.66,\,0.69] & 0.85 [0.84,\,0.86] \\
VQ margin & 0.71 [0.69,\,0.72] & 0.34 [0.33,\,0.36] & 0.35 [0.33,\,0.37] \\
Codeword displacement & 0.80 [0.79,\,0.82] & \textbf{0.69 [0.68,\,0.70]} & \textbf{0.87 [0.86,\,0.88]} \\
Gradient$\times\Delta$ & 0.81 [0.79,\,0.83] & 0.53 [0.51,\,0.55] & 0.81 [0.80,\,0.83] \\
Oracle, frame only & 0.90 [0.89,\,0.91] & 0.85 [0.84,\,0.86] & 0.88 [0.87,\,0.89] \\
Oracle, frame$\to$cell & 0.90 [0.89,\,0.91] & 0.85 [0.84,\,0.87] & 0.89 [0.87,\,0.90] \\
\midrule
$n$ (gated rows) & 433 & 610 & 609 \\
\bottomrule
\end{tabular}}
\caption{Mean AURC [95\% CI] scored in-sample by the ranking recognizer (wav2vec2-base); compare with Table~2 of the paper.}
\end{table}

\section{Matched analysis, all outcomes}
\begin{table}[H]
\centering
\resizebox{\columnwidth}{!}{\begin{tabular}{llrrrrr}
\toprule
Codec & Outcome & pairs & PGD & Gaussian & $\Delta$ [95\% CI] & $p_{\text{Holm}}$ \\
\midrule
DAC & AURC & 55 & 0.89 & 0.72 & \textbf{+0.17 [+0.10,\,+0.25]} & \textbf{0.002} \\
DAC & F-CTM$_{90}$ & 55 & 0.16 & 0.21 & -0.05 [-0.14,\,+0.04] & 1.000 \\
DAC & Rec@5\% & 55 & 0.32 & 0.54 & -0.21 [-1.20,\,+0.61] & 1.000 \\
Mimi & AURC & 76 & 0.85 & 0.78 & \textbf{+0.08 [+0.04,\,+0.11]} & \textbf{0.002} \\
Mimi & F-CTM$_{90}$ & 76 & 0.23 & 0.28 & -0.05 [-0.12,\,+0.02] & 0.732 \\
Mimi & Rec@5\% & 76 & 0.67 & 0.45 & +0.22 [+0.02,\,+0.42] & 0.277 \\
SpeechTok. & AURC & 53 & 0.86 & 0.84 & +0.02 [-0.02,\,+0.06] & 1.000 \\
SpeechTok. & F-CTM$_{90}$ & 53 & 0.23 & 0.19 & +0.04 [-0.03,\,+0.11] & 1.000 \\
SpeechTok. & Rec@5\% & 53 & 0.62 & 0.76 & -0.14 [-0.32,\,+0.03] & 0.732 \\
\bottomrule
\end{tabular}}
\caption{Same-utterance matched PGD vs Gaussian pairs (caliper 0.5 SD), Holm-corrected over nine tests (the paper corrects over its six reported tests, so its $p$-values are slightly smaller).}
\end{table}

\section{LibriSpeech test-other (held-out generalization corpus)}
Same protocol, codecs and evaluators as the main grid (Sec.~2 of the paper), run on 60 LibriSpeech test-other
utterances under a 6-condition subset (Gaussian, ESC-50, Opus, CTC-PGD at two budgets) instead of test-clean's
16. Test-other is the standard harder/noisier companion split used throughout the ASR-robustness literature
(e.g.\ the RVQ-depth/robustness comparison of paper reference~[12]), so this is the most direct
apples-to-apples generalization check available. Oracle beats random in every family, on every codec, with
$n_{\text{gated}}$ from 10 to 109 per cell; damage rates are higher than test-clean throughout (as expected
for a harder corpus) but the qualitative pattern is unchanged.
\begin{table}[H]
\centering
\resizebox{\columnwidth}{!}{\begin{tabular}{llrrrrrrr}
\toprule
Codec & Family & $n_{\text{gated}}$ & dmg & TCR & $\Delta$WER & AURC$_{\text{orc}}$ & AURC$_{\text{rnd}}$ & $\FCTM{90}$ \\
\midrule
DAC & Gaussian & 54 & 0.46 & 0.98 & 0.164 & \textbf{0.75} & 0.49 & 0.25 (0.15--0.52) \\
 & Codec/quant. & 10 & 0.17 & 0.98 & 0.008 & \textbf{0.62} & 0.32 & 0.11 (0.01--0.93) \\
 & Real noise & 25 & 0.42 & 0.90 & 0.099 & \textbf{0.79} & 0.59 & 0.10 (0.06--0.30) \\
 & CTC-PGD & 73 & 0.61 & 0.96 & 0.170 & \textbf{0.91} & 0.73 & 0.08 (0.01--0.15) \\
\midrule
Mimi & Gaussian & 103 & 0.86 & 0.86 & 0.432 & \textbf{0.70} & 0.35 & 0.40 (0.14--0.70) \\
 & Codec/quant. & 19 & 0.33 & 0.85 & 0.057 & \textbf{0.72} & 0.35 & 0.08 (0.01--0.32) \\
 & Real noise & 45 & 0.75 & 0.77 & 0.318 & \textbf{0.72} & 0.44 & 0.30 (0.03--0.60) \\
 & CTC-PGD & 83 & 0.70 & 0.79 & 0.183 & \textbf{0.79} & 0.45 & 0.14 (0.02--0.40) \\
\midrule
SpeechTok. & Gaussian & 109 & 0.93 & 0.90 & 0.578 & \textbf{0.80} & 0.65 & 0.30 (0.09--0.60) \\
 & Codec/quant. & 13 & 0.23 & 0.86 & 0.016 & \textbf{0.74} & 0.51 & 0.03 (0.00--0.38) \\
 & Real noise & 45 & 0.78 & 0.80 & 0.322 & \textbf{0.81} & 0.66 & 0.25 (0.03--0.50) \\
 & CTC-PGD & 91 & 0.80 & 0.80 & 0.216 & \textbf{0.87} & 0.69 & 0.10 (0.03--0.31) \\
\bottomrule
\end{tabular}}
\caption{LibriSpeech test-other, per codec and corruption family (held-out scorer); columns as in Table~1 of the paper.}
\end{table}
\begin{table}[H]
\centering
\resizebox{\columnwidth}{!}{\begin{tabular}{lccc}
\toprule
Ranking & DAC & Mimi & SpeechTok. \\
\midrule
Random & 0.60 [0.57,\,0.64] & 0.40 [0.38,\,0.43] & 0.66 [0.63,\,0.68] \\
Perturbation energy & 0.76 [0.73,\,0.79] & \textbf{0.64 [0.62,\,0.67]} & 0.74 [0.72,\,0.76] \\
RVQ-early & \textbf{0.82 [0.80,\,0.84]} & 0.63 [0.60,\,0.65] & 0.85 [0.83,\,0.87] \\
VQ margin & 0.60 [0.57,\,0.63] & 0.40 [0.37,\,0.42] & 0.38 [0.36,\,0.41] \\
Codeword displacement & 0.71 [0.68,\,0.73] & 0.63 [0.61,\,0.65] & \textbf{0.87 [0.86,\,0.89]} \\
Gradient$\times\Delta$ & 0.55 [0.50,\,0.59] & 0.42 [0.39,\,0.45] & 0.70 [0.67,\,0.73] \\
Oracle, frame only & 0.82 [0.79,\,0.85] & 0.74 [0.71,\,0.76] & 0.82 [0.80,\,0.84] \\
Oracle, frame$\to$cell & 0.82 [0.79,\,0.85] & 0.74 [0.71,\,0.76] & 0.82 [0.80,\,0.84] \\
\midrule
$n$ (gated rows) & 162 & 250 & 258 \\
\bottomrule
\end{tabular}}
\caption{LibriSpeech test-other, ranking ablation (held-out scorer); columns as in Table~2 of the paper.}
\end{table}

\section{Generalization checks}
Held-out AURC and $\FCTM{90}$ (oracle vs random ranking) on FLEURS, real (non-synthetic) noise banks,
and four tokenizers outside the main grid. All use the same protocol with a
compact condition set (Gaussian/pink/brown/bit-crush/ESC-50/CTC-PGD subsets, 30--40 utterances); see the
released configs for exact grids. Oracle beats random in every check. WavTokenizer shows the weakest absolute concentration (both
rankings need almost all of $\mathcal{D}$ to reach 90\% recovery). This is not simply a consequence of having a
single codebook: StableToken, also single-codebook, stays strongly concentrated (AURC $0.85$ vs $0.65$).
\begin{table}[H]
\centering
\resizebox{\columnwidth}{!}{\begin{tabular}{lrrrrr}
\toprule
Check & $n_{\text{gated}}$ & AURC$_{\text{orc}}$ & AURC$_{\text{rnd}}$ & $\FCTM{90}^{\text{orc}}$ & $\FCTM{90}^{\text{rnd}}$ \\
\midrule
FLEURS (2nd corpus) & 425 & 0.65 & 0.40 & 0.50 & 0.89 \\
Real noise (MUSAN/DEMAND) & 221 & 0.85 & 0.61 & 0.10 & 0.40 \\
EnCodec & 113 & 0.84 & 0.71 & 0.15 & 0.40 \\
Qwen3-TTS tokenizer & 114 & 0.88 & 0.65 & 0.05 & 0.40 \\
WavTokenizer & 168 & 0.34 & 0.27 & 0.89 & 0.90 \\
StableToken & 49 & 0.85 & 0.65 & 0.15 & 0.50 \\
\bottomrule
\end{tabular}}
\caption{Generalization checks: mean AURC and median $\FCTM{90}$, held-out scorer.}
\end{table}

\end{document}